\documentclass[10pt,twocolumn,letterpaper]{article}

\usepackage{cuted}
\usepackage[pagenumbers]{cvpr} 

\usepackage{tabularx}

\definecolor{cvprblue}{rgb}{0.21,0.49,0.74}
\usepackage[pagebackref,breaklinks,colorlinks,allcolors=cvprblue]{hyperref}

\def\confName{CVPR}
\def\confYear{2027}

\title{Evaluating and Improving Emotion Alignment in Human-Centric Video Generation via Human Preferences}
\author{
  Haoyuan Xia\textsuperscript{1,2} \quad
  Hui Li\textsuperscript{3} \quad
  Chunyu Li\textsuperscript{3} \quad
  Chaoyang Zhang\textsuperscript{2} \quad
  Hongyan Xiang\textsuperscript{1} \\
  Baoyou Chen\textsuperscript{3} \quad
  Dong Liu\textsuperscript{1} \quad
  Siyu Zhu\textsuperscript{2,3} \\
  \textsuperscript{1}University of Science and Technology of China \quad
  \textsuperscript{2}Shanghai Innovation Institute \quad
  \textsuperscript{3}Fudan University
}
\begin{document}
\maketitle
\begin{abstract}
Despite advances in human-centric video generation, fine-grained alignment between facial expressions and textual emotions remains challenging.
While RLHF offers a promising approach, existing video reward models primarily target general visual, motion, and text--video quality, leaving emotion-specific reward modeling and fine-grained human preference data limited.
To bridge this gap, we introduce EmoPref-12K, a dataset comprising 6.3 k unique prompts and 12 k human-annotated video preference pairs spanning diverse emotion categories, intensities, and temporal dynamics.
We further establish EmoPref-Bench for reward model evaluation and train EmoPref-RM on 12,632 comparisons from human annotations, emotion labels, and captions.
On held-out, in-domain EmoPref-Bench pairs, EmoPref-RM achieves 80.9\% overall accuracy, compared with 67.8\% for the strongest baseline.
We further post-train a video generator with DiffusionNFT using EmoPref-RM, VideoReward, and HPSv3.
Both automated metrics and human evaluations favor the post-trained generator in emotion alignment and video quality, highlighting the value of emotion-specific preference supervision for evaluating and improving text--video emotion alignment.
Unlike description-level emotion preferences,
EmoPref-12K provides human pairwise preferences between candidate generated videos conditioned on a shared fine-grained emotion description; 
to our knowledge,
it is the first dataset with this specific supervision.
The dataset and code are availabel at \url{https://github.com/fudan-generative-vision/EmoPref}.
\end{abstract}

\begin{figure}[t]
    \centering
    \includegraphics[width=\linewidth]{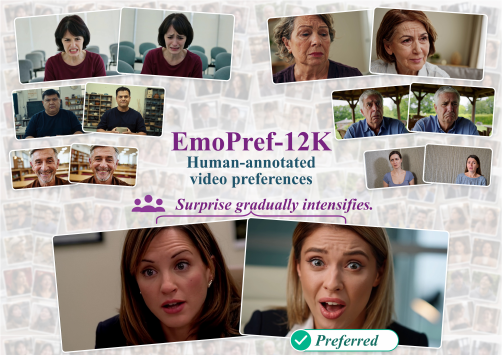}
    \caption{\textbf{Overview of the proposed EmoPref-12K dataset.} 
    The dataset comprise 12 k human-annotated video preference dataset for fine-grained emotion alignment in video generation.}
    \label{fig:teaser}
\end{figure}

\section{Introduction}
\label{sec:intro}

In recent years, video generation technology has rapidly evolved from basic content synthesis to the generation of high-quality, long-duration videos~\cite{li2026posttrainingsurvey,yang2025cogvideox,meng2026holocine}.
Improvements in visual fidelity, temporal coherence, and generation efficiency~\cite{ding2025dollar,yin2025causvid} have opened new possibilities for human-centric content creation, with applications in filmmaking, online education, and virtual assistants~\cite{li2025openhumanvid,cui2025hallo3,wang2025emotivetalk,liu2025moee}.
However, the quality of human-centric videos depends not only on visual fidelity and realistic motion, but also on how faithfully facial expressions convey the emotions described in textual prompts~\cite{lin2025mvportrait,jiang2025emocast}.
Aligning facial expressions with fine-grained textual emotion descriptions remains challenging in human-centric video generation.

Recent approaches~\cite{wang2025instructavatar,wang2026expportrait,ji2026portraitdirector,liu2025moee} enhance emotional expressiveness through reference-based motion transfer, emotion-conditioned generation, and natural-language guidance.
Structured action-unit representations further enable fine-grained facial control and text-driven emotion editing~\cite{lyu2026auhead,liu2026emodifftalk}.
Nevertheless, enhanced generative capabilities, such as improved expressiveness and controllability, do not necessarily ensure adherence to the emotion category, intensity, and temporal dynamics specified in a prompt.
For example, a broad smile may convey happiness but fail to satisfy a request for a subtle smile that gradually emerges. 
Existing emotion classification accuracy, action-unit prediction errors, and text--video similarity metrics~\cite{lyu2026auhead,lin2025mvportrait} require explicit validation for prompt-conditioned alignment. 
We therefore develop a human-preference-based metric for perceived facial-expression alignment with textual prompts.

\begin{figure*}[t]
    \centering
    \includegraphics[width=\linewidth]{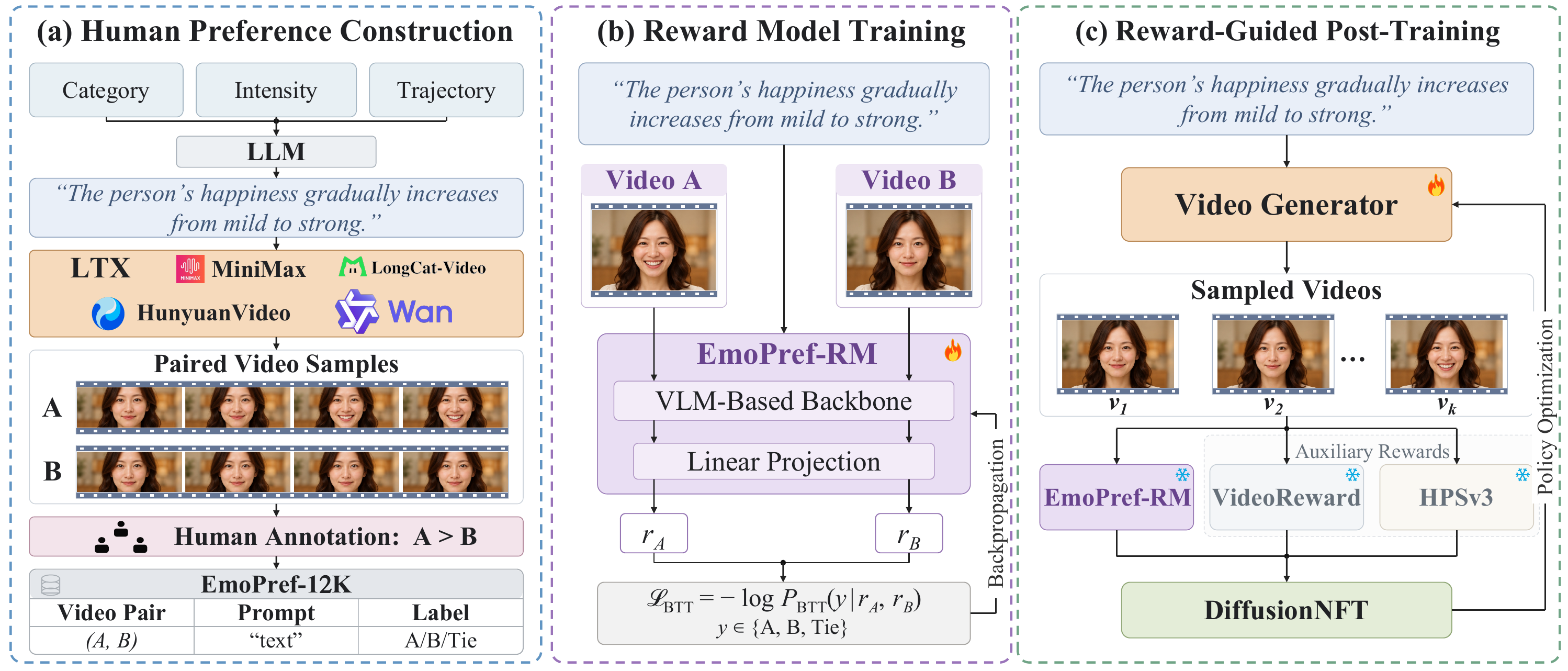}
    \caption{\textbf{Overview of the proposed emotion alignment pipeline.}
    (a) Human preference construction.
    LLM-generated prompts specifying emotion category, intensity, and temporal trajectory are used to synthesize candidate videos across multiple generators, followed by pairwise human annotation to construct EmoPref-12K.
    (b) Reward model training.
    EmoPref-RM is trained on preference pairs using the Rao--Kupper extension of the Bradley--Terry model~\cite{rao1967ties} to produce a scalar score reflecting a video's alignment with the corresponding prompt.
    (c) Reward-guided post-training.
    For each prompt, generated candidate videos are evaluated using EmoPref-RM, VideoReward, and HPSv3.
    The scores for each video are aggregated to fine-tune the video generator using DiffusionNFT.}
    \label{fig:overview}
\end{figure*}

Reinforcement learning from human feedback (RLHF) provides a post-training framework for aligning generative models with human preferences~\cite{christiano2017preferences,ouyang2022instructions,li2026posttrainingsurvey}.
Building on pretrained visual competence, RLHF leverages reward signals to steer generation toward specific objectives such as emotion alignment.
Related preference- and reward-based approaches~\cite{shen2026ipro,tan2026flowportrait,xu2023imagereward,liu2025videoreward,liu2025videodpo} have improved visual and motion quality as well as prompt adherence in image and video generation, with task-specific rewards further addressing identity preservation and portrait expressiveness.
Although concurrent work such as EmoReward~\cite{zheng2026emoreward} calibrates fusion weights over frozen scorers during RL rollouts without updating evaluator parameters, accurately judging subtle expression intensities and temporal transitions requires learning an end-to-end reward model directly from human preferences.
However, human preference data and benchmarks for training and evaluating such emotion reward models remain scarce.

Existing emotion datasets support emotion understanding and generation through category and intensity labels, 
natural-language descriptions, and text--video pairs~\cite{wang2020mead,jiang2020dfew,liu2022mafw,wang2025instructavatar,jiang2025emocast,qiu2026emovid}. 
EmoPrefer and EAPO study preferences over alternative descriptions of a fixed video~\cite{lian2026emoprefer,huang2026eapo}, 
whereas related work learns preferences for audio-driven 3D facial motion~\cite{wu2026fmreward} and ranks listener expressions under social conditioning~\cite{chen2026facialpreference}. 
Our setting instead compares candidate generated videos against a shared target emotion description, directly supervising prompt-conditioned text--video emotion alignment.

To address these limitations, we present an emotion alignment framework for video generation (Fig.~\ref{fig:overview}).
First, we introduce \textbf{EmoPref-12K}, a human-annotated preference dataset comparing candidate videos on how faithfully their facial expressions convey the target emotion across diverse categories, intensities, and temporal dynamics.
We further establish \textbf{EmoPref-Bench} to evaluate fine-grained text--video emotion alignment across category, intensity, and description matching as well as human preference agreement.
Moreover, we propose \textbf{EmoPref-RM}, an emotion-specific reward model scoring text--video emotion alignment, which outperforms existing video reward models in both matching accuracy and human agreement.
Finally, we use EmoPref-RM alongside VideoReward~\cite{liu2025videoreward} and HPSv3~\cite{ma2025hpsv3} for generator post-training via DiffusionNFT~\cite{zheng2026diffusionnft}, with pairwise human evaluations separately assessing emotion alignment and visual quality.

Our contributions center on emotion-specific preference supervision and its empirical validation:
\begin{itemize}
    \item We introduce \textbf{EmoPref-12K}, a human-annotated dataset of pairwise preferences between candidate videos conditioned on a shared fine-grained emotion description.
    \item We establish \textbf{EmoPref-Bench} to evaluate reward models across emotion categories, intensities, and temporal trajectories, and analyze the complementary roles of human-annotated, label-derived, and caption-derived supervision.
    \item We show that \textbf{EmoPref-RM} improves agreement with human judgments and that reward-guided post-training improves generator emotion alignment while preserving visual and motion quality, demonstrating how emotion-specific supervision shapes downstream behavior.
\end{itemize}

\section{Related Work}
\label{sec:related_work}

\noindent\textbf{Reward Modeling and Alignment for Video Generation.}
Reinforcement learning from human feedback (RLHF) has proven effective for aligning generative models with human preferences~\cite{ouyang2022instructions,li2026posttrainingsurvey}.
For video evaluation, VideoReward~\cite{liu2025videoreward} and SoliReward~\cite{lian2026solireward} learn multi-dimensional or refined pairwise preferences over visual quality, motion, and text alignment.
Evaluation granularity is further refined through criterion-level expert judgments~\cite{tong2025mjvideofinegrainedbenchmarkingrewarding}, binary question decomposition~\cite{xu2026visionreward}, explicit reasoning~\cite{he2025videoscore2thinkscoregenerative}, and unified multimodal scoring~\cite{wang2026unifiedrewardmodelmultimodal}.
These rewards guide generator post-training through direct preference optimization~\cite{liu2025videodpo}, reward-weighted likelihood~\cite{wang2025lift}, gradient backpropagation~\cite{prabhudesai2024vader}, and online reinforcement learning~\cite{xue2025dancegrpo,zheng2026diffusionnft}.
While human-centric rewards address identity preservation~\cite{shen2026ipro} as well as portrait expressiveness and lip synchronization~\cite{tan2026flowportrait}, reward modeling dedicated to fine-grained text--video emotion alignment remains underexplored.

\noindent\textbf{Emotion Control in Human-Centric Video Generation.}
Existing approaches steer facial expressions through driving videos~\cite{drobyshev2024emoportraits,wang2026expportrait}, learned emotion representations and experts~\cite{wang2025emotivetalk,liu2025moee}, or natural-language instructions~\cite{wang2025instructavatar,lin2025mvportrait,jiang2025emocast}.
For finer structural control, recent methods disentangle expression from head pose and local motion~\cite{tan2024edtalk,ji2026portraitdirector} or leverage explicit action-unit representations for synthesis and editing~\cite{lyu2026auhead,liu2026emodifftalk}.
Beyond architectural conditioning, concurrent work EmoReward~\cite{zheng2026emoreward} explores emotional post-training by reweighting frozen heuristic and semantic scorers across training runs.
EmoTrace-Bench~\cite{emotracebench2026} further evaluates emotion generation and intensity control using 448 controlled prompts and 5,376 generated videos.
Our setting is complementary: human pairwise video supervision for learned reward modeling, covering three intensity levels and five explicit temporal trajectories.

\noindent\textbf{Emotion Datasets and Preference Supervision.}
Existing emotion datasets such as DFEW~\cite{jiang2020dfew}, FERV39k~\cite{wang2022ferv39k}, and MAFW~\cite{liu2022mafw} offer categorical annotations in the wild, while MEAD~\cite{wang2020mead} provides category and intensity labels in controlled recordings, and Aff-Wild2~\cite{kollias2019affwild2} supplies frame-level valence--arousal and action-unit annotations.
Beyond recognition, textual descriptions curated in MAFW~\cite{liu2022mafw}, InstructAvatar~\cite{wang2025instructavatar}, ETTH~\cite{jiang2025emocast}, and EmoVid~\cite{qiu2026emovid} support text-conditioned generation.
Although EmoPrefer~\cite{lian2026emoprefer} and EAPO~\cite{huang2026eapo} recently explored preference supervision by ranking alternative descriptions for a fixed video, 
to our knowledge, 
no publicly available dataset provides human pairwise preferences between candidate generated videos conditioned on the same fine-grained emotion description. 
\section{Preference Data and Benchmark}
\label{sec:preference_data}

\begin{figure*}[t]
    \centering
    \includegraphics[width=\linewidth]{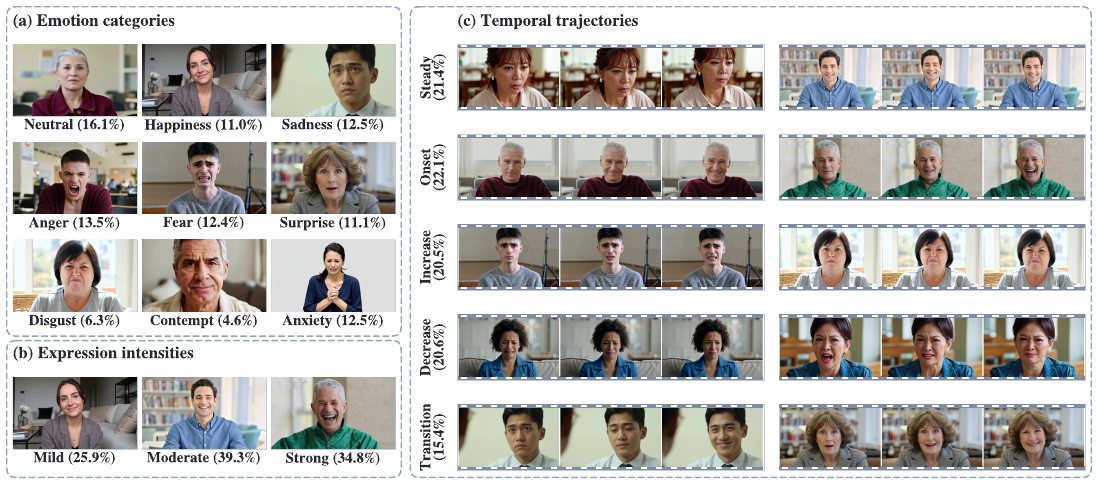}
    \caption{\textbf{Overview and statistics of emotion attributes in EmoPref-12K.} 
    We characterize target expressions by (a) nine emotion categories, (b) three expression intensity levels, and (c) five temporal trajectories, with dataset proportions shown in parentheses.}
    \label{fig:dataset}
\end{figure*}

\subsection{Emotion Attributes}
\label{sec:emotion_attributes}
As shown in Fig.~\ref{fig:dataset}, 
we characterize facial expressions along three dimensions: emotion category, expression intensity, and temporal trajectory. 
Extending MEAD~\cite{wang2020mead} with anxiety yields eight non-neutral categories---anger, contempt, disgust, fear, happiness, sadness, surprise, and anxiety---together with neutral. 
Expression strength is discretized into mild, moderate, and strong. 
We operationally define five temporal trajectories: (1) steady expression, which maintains a fixed category and intensity; 
(2) onset from neutral, which begins at neutral and reaches a specified target state; 
(3) intensity increase and (4) intensity decrease, 
which preserve the category while moving between two distinct intensity levels in the specified direction; 
and (5) cross-emotion transition, 
which moves from a specified source category to a distinct target category. 
Prompts specify the initial and final categories and intensities where applicable; 
transition timing and duration are otherwise unconstrained. 
Annotators evaluate these states and their ordering over the complete video rather than isolated frames.

\subsection{EmoPref-12K: Human-Annotated Preference Data}
\label{sec:EmoPref-12K}
\begin{figure}[t]
    \centering
    \includegraphics[width=\linewidth]{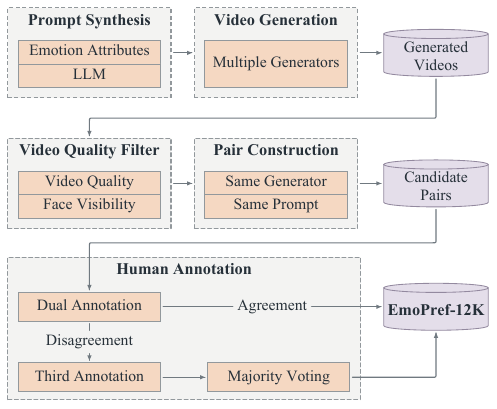}
    \caption{\textbf{Data construction pipeline of EmoPref-12K.}}
    \label{fig:emopref-pipeline}
\end{figure}

To establish direct human supervision for fine-grained text--video emotion alignment, we construct EmoPref-12K, a dataset of 12,000 human-annotated video preference pairs across $6.3$k unique generation prompts, for fine-grained text--video emotion alignment.
Figure~\ref{fig:dataset} summarizes the emotion attribute statistics.
Human annotations yield balanced strict preferences between Video A (30.6\%) and Video B (29.4\%), with the remaining 40.0\% labeled as ties.
The data construction pipeline is shown in Fig.~\ref{fig:emopref-pipeline}.

\noindent\textbf{Prompt synthesis.}
To cover the fine-grained emotion attribute space, we first construct template-based prompts by combining emotion categories, intensity levels, and temporal trajectories.
We then use Gemma-3-12B~\cite{gemmateam2025gemma3} to expand these prompts with diverse descriptions of human subjects and scenes and refine their wording while preserving the specified emotion attributes.
Each rewritten prompt is validated for attribute preservation; near-duplicate prompts are removed, and EmoPref-12K is split at the prompt level.

\noindent\textbf{Video generation and pair construction.}
Conditioned on these prompts, we generate candidate videos across five representative video  generators: LTX-2.3~\cite{lightricks2026ltx23}, MiniMax-H3~\cite{minimax2026h3}, LongCat-Video~\cite{meituan2025longcatvideo}, HunyuanVideo-1.5~\cite{tencent2025hunyuanvideo15}, and Wan2.2-T2V-A14B~\cite{wan2025wan22}.
Before constructing preference pairs, we filter the generated videos based on overall visual quality and face visibility.
To eliminate confounding factors arising from discrepancies across base models and to prevent annotators from relying on generator-specific style cues rather than emotion alignment~\cite{emoprefer2026shortcut}, 
each candidate video pair is strictly sampled from the same generator under the identical emotion description.

\noindent\textbf{Annotation protocol.}
Annotators assess each pair for alignment in emotion category, expression intensity, and temporal trajectory before assigning an overall preference label: $v_A$ preferred, $v_B$ preferred, or a \textit{tie} when neither candidate is preferred.
In the first round, each pair is independently evaluated by two annotators and retained if they agree on the overall preference.
Pairs with initial disagreement are evaluated independently by a third annotator in the second round. 
These pairs are retained only if at least two of the three annotators agree, 
and their final labels are assigned by majority vote. 
The pairs retained from both rounds constitute EmoPref-12K.

\subsection{Label- and Caption-Derived Preferences}
\label{sec:auxiliary_data}

In addition to pairwise human annotations, 
we incorporate \textit{label-derived} and \textit{caption-derived} preference pairs into both our training corpus and evaluation benchmark ~\cite{wang2020mead,livingstone2018ravdess,liu2022mafw,jiang2020dfew,zhang2025videmo}. 
To prevent source-level leakage, 
we remove near-duplicate videos and construct group-disjoint training and benchmark splits before pair construction.
Real videos are grouped by source clip and actor, 
and generated videos by source video and prompt. 
All captions and derived pairs inherit these assignments, 
ensuring that no source video, actor, caption, or prompt appears in both splits. 

\noindent\textbf{Label-derived video preferences.}
\label{sec:emotion_label_data}
Emotion category and intensity labels provide a basis for learning to distinguish whether a video matches a requested emotion and its intensity level.
To instill fundamental awareness of emotion categories and expression intensities into the reward model, we construct 3,620 pairwise video comparisons from MEAD~\cite{wang2020mead} and RAVDESS~\cite{livingstone2018ravdess}, 
which provide three and two intensity levels, respectively (neutral excluded in both).
As videos in these datasets are captured in strictly controlled environments, comparing them largely eliminates non-emotional visual discrepancies.
Under a shared synthesized target description, we can curate two orthogonal comparison regimes:
(1)~\textit{Category comparisons}, which hold expression intensity constant while varying the emotion category, strictly favoring the candidate matching the target description; and
(2)~\textit{Intensity comparisons}, which fix the category and vary only the intensity level, favoring the video faithful to the target (penalizing both over- and under-expressions).

\noindent\textbf{Caption-derived description preferences.}
\label{sec:emotion_caption_data}
While video-level preferences supervise text-to-video ranking ($P(v_w \succ v_l \mid p)$, where $p$ denotes the target emotion description), relying solely on them risks biasing the reward model toward prompt-conditioned video filtering while neglecting text-side semantic fidelity.
To improve bidirectional alignment, we introduce 2,075 caption-derived preferences ($P(p_w \succ p_l \mid v)$) evaluating which textual description better matches the target video.
Based on the fine-grained emotion captions and category annotations provided by Emo-CFG~\cite{zhang2025videmo} for MAFW~\cite{liu2022mafw} and DFEW~\cite{jiang2020dfew} videos, we filter out compound or ambiguous cases and construct caption pairs that differ solely in their emotion category.
For each video with a single-category annotation, its matching caption is paired with a contrasting description whose emotion category is uniformly sampled from the remaining classes.
All pairs are manually verified for semantic validity and labeled with the matching description preferred.

\subsection{EmoPref-Bench}
\label{sec:EmoPref-Bench}

To systematically evaluate reward models on fine-grained emotion alignment, we establish EmoPref-Bench. 
Strictly disjoint from the training set, the benchmark comprises 1,000 curated comparison pairs, evenly divided into two evaluation protocols: objective \textit{emotion matching} based on ground-truth annotations and subjective \textit{human preference agreement} on generated videos. 

\noindent\textbf{Objective Emotion Matching.}
The 500 annotation-derived comparisons in this subset assess the reward model's fundamental ability to discriminate discrete emotional attributes across three tasks:
(1) \textit{Emotion Category Matching} includes 150 comparisons where the model must favor the video that accurately reflects the target emotion class.
(2) \textit{Expression Intensity Matching} comprises 150 pairs that hold the emotion category constant to evaluate sensitivity to varying intensities. To prevent directional bias, the targets are strictly balanced, favoring higher intensity in 75 comparisons and lower intensity in the remaining 75.
(3) \textit{Emotion Description Matching} contains 200 pairs that fix the video and contrast a matching textual description against a mismatched alternative, thereby testing the model's bidirectional semantic fidelity.

\noindent\textbf{Human Preference Agreement.}
To directly assess the agreement between the reward model's judgments and human preferences, this subset introduces 500 human-annotated video pairs with strict preference labels. 
For a comprehensive evaluation of dynamic affective processes, we uniformly sample 100 pairs for each of the five temporal trajectories defined in Sec.~\ref{sec:emotion_attributes}.
Further details on dataset statistics and annotation protocols can be found in the supplementary material.

\section{Reward Modeling and Video Post-Training}
\label{sec:method}

\subsection{EmoPref-RM}
\label{sec:EmoPref-RM}
We build EmoPref-RM on Qwen3-VL-4B-Instruct~\cite{bai2025qwen3vl} with a scalar reward head for text--video emotion alignment.
Following VideoReward~\cite{liu2025videoreward}, we append a dedicated reward token to the text prompt and apply a linear projection to its final-layer hidden state.
As shown in Fig.~\ref{fig:overview}(b), EmoPref-RM assigns each video--text pair $x = (v, p)$ a scalar score $r_\theta(v, p)$ measuring the alignment between the facial expressions in video $v$ and the emotion description $p$.

We jointly train on the three preference sources in Sec.~\ref{sec:preference_data}, using score differences to compare videos under a shared description or alternative descriptions of a targeted video.
To accommodate human-annotated ties, we adopt the Rao--Kupper extension of the Bradley--Terry model~\cite{rao1967ties}.
For a comparison $(x_A,x_B)$, let $\Delta_\theta=r_\theta(x_A)-r_\theta(x_B)$.
The label $c\in\{A,B,T\}$ indicates a preference for $x_A$, a preference for $x_B$, or a tie, respectively.
Writing $P(c)=P_\theta(c\mid x_A,x_B;\kappa)$, the three preference probabilities are
\begin{equation}
\begin{aligned}
P(A)&=\sigma(\Delta_\theta-\log\kappa),\\
P(B)&=\sigma(-\Delta_\theta-\log\kappa),\\
P(T)&=(\kappa^2-1)P(A)P(B),
\end{aligned}
\label{eq:btt_outcomes}
\end{equation}
where $\sigma$ is the sigmoid function and $\kappa>1$ controls the probability of ties.
We minimize the negative log-likelihood over both tied and non-tied comparisons:
\begin{equation}
\mathcal L_{\mathrm{BTT}}
=-\mathbb E_{(x_A,x_B,c)\sim\mathcal D}
\bigl[\log P_\theta(c\mid x_A,x_B;\kappa)\bigr],
\label{eq:emotion_btt}
\end{equation}
where $\mathcal D$ denotes the training set of preference comparisons.

\subsection{Emotion-Guided Video Post-Training}
\label{sec:diffusionnft}
As illustrated in Fig.~\ref{fig:overview}(c), we post-train Wan2.2-TI2V-5B~\cite{wan2025wan22ti2v5b} to enhance emotion alignment while preserving visual and motion quality.
Specifically, we combine three reward components: the emotion-alignment score from EmoPref-RM, frame-averaged image preference scores from HPSv3~\cite{ma2025hpsv3}, and the sum of visual and motion quality scores from VideoReward~\cite{liu2025videoreward}.
For efficient optimization, we adopt DiffusionNFT~\cite{zheng2026diffusionnft}, which updates the generator via the forward diffusion process without storing full denoising trajectories.
Following GDPO~\cite{liu2026gdpo}, each reward component is standardized within prompt-specific rollout groups before weighted aggregation; the weighted sum is batch-standardized into advantages, which are clipped and linearly mapped to $[0,1]$ as weights for DiffusionNFT's positive and negative objectives.
To preserve pretrained generative priors, we add a velocity-prediction penalty between the current generator and the frozen base model, optimizing only LoRA~\cite{hu2022lora} parameters while keeping the base generator and reward models frozen.

\section{Experiments}
\label{sec:experiments}

\subsection{Implementation Details}
\label{sec:details}
\noindent\textbf{Reward model training and inference.}
We train EmoPref-RM by applying LoRA to its Qwen3-VL-4B-Instruct backbone and minimizing the BTT objective.
Excluding the held-out splits, we aggregate all remaining non-tied pairs and 1,000 tied pairs from the human-annotated data with the label- and caption-derived preferences, yielding 12,632 training pairs.
We optimize the model for three epochs using AdamW with a learning rate of $2\times10^{-5}$ and an effective batch size of 16 pairs.
During both training and inference, video frames are sampled at 2\,fps.

\noindent\textbf{Generator post-training.}
We post-train Wan2.2-TI2V-5B for text-to-video (T2V) generation with DiffusionNFT for 300 iterations.
At each iteration, we sample 8 prompts and generate a group of 8 rollout videos for each prompt.
The LoRA parameters are optimized using Adam with a learning rate of $5\times10^{-5}$.
We use 20 denoising steps for training rollouts and 50 for evaluation, with a classifier-free guidance (CFG) scale of 5.0 in both cases.
In both settings, we generate 81-frame videos at a resolution of $832\times704$ and 16\,fps.
Further implementation details, evaluation protocols, and reward model ablations are provided in the supplementary material.

\subsection{Reward Model Evaluation}
\label{sec:EmoPref-RM_eval}

\begin{table*}[t]
    \centering
    \caption{
        \textbf{Preference accuracy on EmoPref-Bench.}
        We report pairwise accuracy (\%) by task, over all pairs within each group (Avg.), and across the full benchmark (Overall accuracy).
        Best and second-best scores in each column are \textbf{bold} and \underline{underlined}, respectively.
    }
    \label{tab:reward_model_comparison}
    \small
    \setlength{\tabcolsep}{3.5pt}
    \resizebox{\textwidth}{!}{%
    \begin{tabular}{l*{11}{c}}
        \toprule
        Reward model
        & \multicolumn{4}{c}{Objective Emotion Matching} & \multicolumn{6}{c}{Human Preference Agreement} & \\
        \cmidrule(lr){2-5}
        \cmidrule(lr){6-11}
        \noalign{\vskip -2pt}
        & Category & Intensity & Description & Avg. & Steady & Increase & Decrease & Onset & Transition & Avg.
        & \shortstack{Overall\\accuracy} \\
        \midrule
        VideoReward
        & 78.0 & 50.7 & 72.0 & 67.4 & \underline{64.0} & 55.0 & \underline{63.0} 
        & \underline{71.0} & 61.0 & 62.8 & 65.1 \\
        MJ-VIDEO & 78.7 & 48.0 & \underline{79.0} & 69.6 & 48.0 & 55.0 & 61.0 & 52.0 & 56.0 & 54.4 & 62.0 \\
        SoliReward & 78.0 & 50.7 & 69.0 & 66.2 & 57.0 & 58.0 & 52.0 & 62.0 & 58.0 & 57.4 & 61.8 \\
        UnifiedReward & 71.3 & 44.7 & 75.5 & 65.0 & 63.0 & 55.0 & 55.0 & 57.0 & \underline{71.0} & 60.2 & 62.6 \\
        VisionReward-Video & 67.3 & 30.0 & 63.0 & 54.4 & 37.0 & 40.0 & 41.0 & 41.0 & 52.0 & 42.2 & 48.3 \\
        VideoScore2 & 71.3 & 55.3 & 69.0 & 65.6 & 52.0 & 47.0 & 56.0 & 51.0 & 57.0 & 52.6 & 59.1 \\
        \midrule
        Qwen3-VL-4B-Instruct & \underline{79.0} & \underline{56.0} & 78.8 & \underline{72.0} & 58.0 & \underline{68.5} & 60.5 & 69.5 & 61.0 & \underline{63.5} & \underline{67.8} \\
        \textbf{EmoPref-RM (Ours)} & \textbf{86.7} & \textbf{78.0} & \textbf{87.0} & \textbf{84.2} & \textbf{77.0} & \textbf{69.0} & \textbf{75.0} & \textbf{84.0} & \textbf{83.0} & \textbf{77.6} & \textbf{80.9} \\
        \bottomrule
    \end{tabular}%
    }
\end{table*}

We benchmark EmoPref-RM on EmoPref-Bench against six representative video reward models: VideoReward~\cite{liu2025videoreward}, MJ-VIDEO~\cite{tong2025mjvideofinegrainedbenchmarkingrewarding}, SoliReward~\cite{lian2026solireward}, UnifiedReward~\cite{wang2026unifiedrewardmodelmultimodal}, VisionReward-Video~\cite{xu2026visionreward}, and VideoScore2~\cite{he2025videoscore2thinkscoregenerative}.
Following their official implementations, we extract each baseline's text--video alignment score when available and evaluate accuracy across both objective emotion matching and human preference agreement.
We further evaluate the Qwen3-VL-4B-Instruct backbone as a zero-shot pairwise evaluator, reporting order-averaged accuracy across both candidate orderings.

\begin{figure}[t]
    \centering
    \includegraphics[width=\columnwidth]{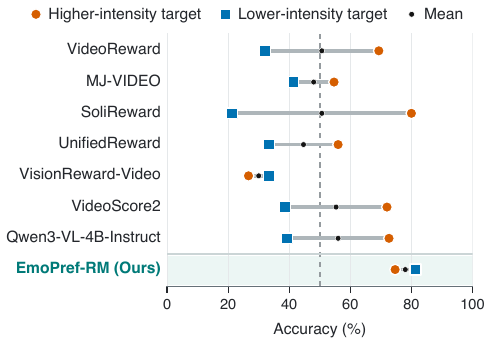}
    \caption{\textbf{Directional bias analysis in intensity comparison.}}
    \label{fig:intensity_bias}
\end{figure}

As shown in Table~\ref{tab:reward_model_comparison}, EmoPref-RM achieves 80.9\% overall accuracy, outperforming the strongest overall baseline (Qwen3-VL-4B-Instruct) and the best video reward baseline (VideoReward) by 13.1 and 15.8 percentage points, respectively.
On objective emotion matching, whereas baselines degrade sharply on fine-grained \textit{Intensity} discrimination, EmoPref-RM reaches 78.0\% while also leading in \textit{Category} (86.7\%) and \textit{Description} (87.0\%) matching; it further averages 77.6\% on human preference agreement.
To diagnose why baselines struggle with \textit{Intensity} discrimination, we disaggregate accuracy across the 75 higher- and 75 lower-intensity targets.
As shown in Fig.~\ref{fig:intensity_bias}, most baselines exhibit a severe directional bias toward more exaggerated expressions: they perform well when a stronger expression is requested, but fall well below random chance (50\%) when the prompt specifies a milder one.
In contrast, EmoPref-RM overcomes this bias and maintains consistently high accuracy across both intensity targets.

\begin{figure}[t]
    \centering
    \includegraphics[width=\linewidth]{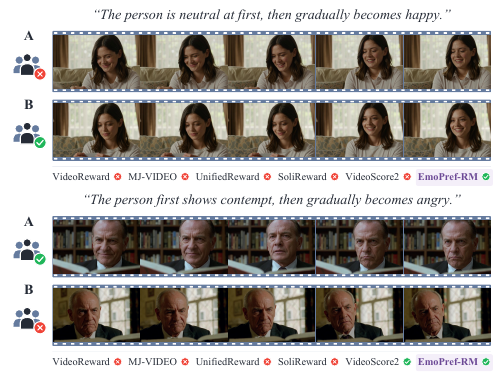}
    \caption{\textbf{Qualitative comparison of reward models on EmoPref-Bench.}
    Each example presents two candidate videos generated from the same target emotion description, with human preference annotations marked alongside the videos.}
    \label{fig:reward}
\end{figure}

To examine whether EmoPref-RM grounds its judgments in facial and temporal cues, we sample 100 preferred videos across the four dynamic trajectories in EmoPref-Bench (25 each) and evaluate forward and time-reversed frame sequences against original and direction-reversed prompts under original, frame-shuffled, and face-masked inputs.
As shown in Table~\ref{tab:facial_temporal_dependence}, bidirectional consistency drops from 86.0\% on original videos to 28.0\% after frame shuffling and 6.0\% after face masking, driving single-direction preferences ($P_{\mathrm{F}}$ and $P_{\mathrm{R}}$) toward random chance.
This demonstrates that EmoPref-RM relies on both facial cues and temporal expression dynamics when assessing text--video emotion alignment.
Qualitative examples in Fig.~\ref{fig:reward} illustrate cases in which recognizing the emotion category alone is insufficient and the correct preference depends on the direction of temporal dynamic.

\begin{table}[t]
    \centering
    \caption{\textbf{Facial and temporal sensitivity of EmoPref-RM} (\%). 
    $P_{\mathrm{F}}$ and $P_{\mathrm{R}}$ denote the percentage of videos where the model favors the original prompt under forward and time-reversed playback, respectively. 
    \textit{Bidirectional} measures the percentage of videos where the model favors the original prompt forward and the reversed prompt backward.}
    \label{tab:facial_temporal_dependence}
    \small
    \setlength{\tabcolsep}{5pt}
    \renewcommand{\arraystretch}{1.12}
    \begin{tabular*}{\columnwidth}{@{\extracolsep{\fill}}lrrr@{}}
        \toprule
        Input condition & $P_{\mathrm{F}}\uparrow$ & $P_{\mathrm{R}}\downarrow$ & Bidirectional$\uparrow$ \\
        \midrule
        Original & \textbf{91.0} & \textbf{6.0} & \textbf{86.0} \\
        Frame shuffling & 47.0 & 47.0 & 28.0 \\
        Face masking & 42.0 & 39.0 & 6.0 \\
        \bottomrule
    \end{tabular*}
\end{table}

\subsection{EmoPref-RM-Guided Video Post-Training}
\label{sec:rl_results}

\begin{figure}[t]
    \centering
    \includegraphics[width=0.9\linewidth]{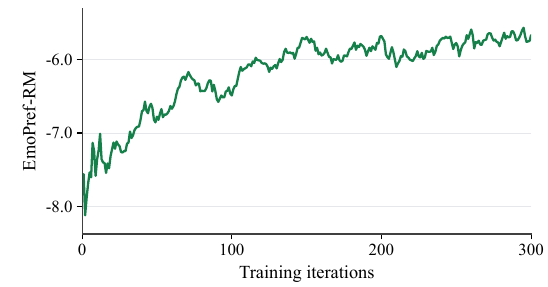}
    \caption{\textbf{EmoPref-RM reward curve during generator post-training.}}
    \label{fig:curve}
\end{figure}

\noindent\textbf{Optimization dynamics and quantitative evaluation.}
As shown in Fig.~\ref{fig:curve}, the emotion alignment reward exhibits an overall upward trend during DiffusionNFT post-training, with rapid gains in the early iterations followed by more gradual improvement.
To quantitatively evaluate post-training effectiveness, we compare the pre-trained and post-trained generators on 160 held-out emotion-related prompts across both training reward metrics (EmoPref-RM, VQ, MQ, and HPSv3) and external perceptual metrics—aesthetic (Aes.) and technical (Tech.) quality from DOVER~\cite{wu2023exploring}, aesthetic quality (AQ) and background consistency (BC) from VBench~\cite{huang2024vbench}, and first-frame facial identity similarity via ArcFace~\cite{deng2019arcface}.
As reported in Table~\ref{tab:post_training_eval}, the post-trained generator outperforms the pre-trained baseline across every metric, boosting the mean emotion reward alongside consistent gains in video quality, temporal stability, and subject identity consistency.

\begin{table*}[t]
    \centering
    \caption{\textbf{Quantitative comparison before and after post-training across reward and external metrics}}
    \label{tab:post_training_eval}
    \small
    \setlength{\tabcolsep}{5pt}
    \renewcommand{\arraystretch}{1.10}
    \begin{tabular*}{\textwidth}{@{\extracolsep{\fill}}lrrrrrrrrr@{}}
        \toprule
        Model
        & EmoPref-RM$\uparrow$ & VQ$\uparrow$ & MQ$\uparrow$ & HPSv3$\uparrow$
        & Aes.$\uparrow$ & Tech.$\uparrow$
        & AQ$\uparrow$ & BC$\uparrow$
        & ArcFace$\uparrow$ \\
        \midrule
        Pre-trained
        & $-7.366$ & 0.949 & 1.842 & 9.016
        & 99.44 & 15.04
        & 57.59 & 98.09
        & 0.84 \\
        Post-trained
        & $\mathbf{-6.035}$ & \textbf{1.725} & \textbf{2.930} & \textbf{9.662}
        & \textbf{99.72} & \textbf{15.71}
        & \textbf{60.42} & \textbf{98.18}
        & \textbf{0.89} \\
        \bottomrule
    \end{tabular*}
\end{table*}

\begin{figure}[t]
    \centering
    \includegraphics[width=\linewidth]{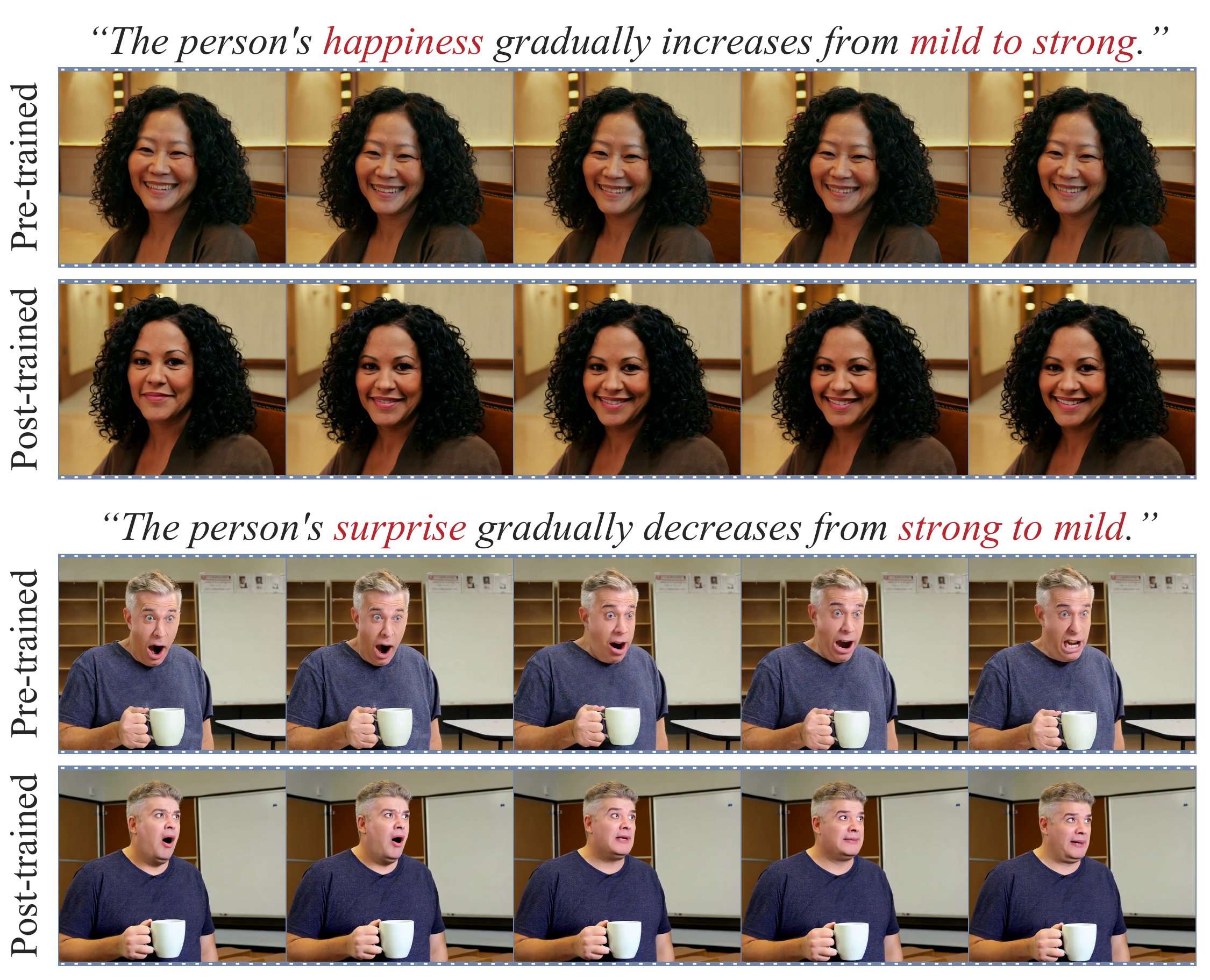}
    \caption{\textbf{Qualitative comparison before (top) and after (bottom) post-training.}}
    \label{fig:qualitative}
\end{figure}

\begin{figure}[t]
    \centering
    \includegraphics[width=\linewidth]{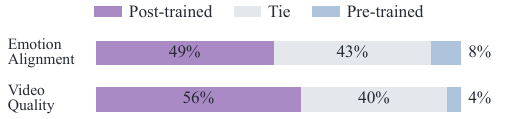}
    \caption{\textbf{Human evaluation on emotion alignment and video quality}}
    \label{fig:human_eval}
\end{figure}

\noindent\textbf{Qualitative comparisons and user study.}
Beyond numerical metrics, Fig.~\ref{fig:qualitative} visually compares videos generated before and after post-trained.
Compared with the pre-trained generator, the post-trained model exhibits superior temporal dynamics, capturing the requested intensity changes more faithfully while retaining recognizable target emotion categories.
Furthermore, to assess human preference, three annotators independently perform pairwise evaluations on the held-out prompts for emotion alignment and video quality.
As shown in Fig.~\ref{fig:human_eval}, the post-trained generator substantially outperforms the pre-trained baseline on both criteria, confirming that our post-training enhances emotion alignment alongside visual quality.
Additional qualitative results and post-training experiments on other video generators are presented in the supplementary material.

\subsection{Ablation Studies}
\label{sec:ablation}

\noindent\textbf{Preference data composition.}
To evaluate the effectiveness of our preferences composition, we retrain EmoPref-RM by removing each preference subset individually.
As shown in Table~\ref{tab:data_source_ablation}, the full training set achieves the highest accuracy across all evaluation protocols.
Removing human-annotated preferences leads to the largest drop in Human Preference Agreement (77.6\% to 68.0\%), highlighting the importance of direct human feedback.
In contrast, excluding label-derived preferences causes the most pronounced decline in Objective Emotion Matching (84.2\% to 77.0\%), indicating the value in learning discriminative emotion attributes.
Removing caption-derived preferences reduces performance on both protocols, suggesting additional benefits from video--text description comparisons.
Together, these results demonstrate the complementary contributions of different preferences to emotion reward modeling.

\begin{table}[t]
    \centering
    \caption{\textbf{Ablation on preference data composition.}
    Pairwise accuracy (\%) on EmoPref-Bench.}
    \label{tab:data_source_ablation}
    \small
    \setlength{\tabcolsep}{4pt}
    \renewcommand{\arraystretch}{1.10}
    \begin{tabular*}{\columnwidth}{@{\extracolsep{\fill}}lccc@{}}
        \toprule
        Training data
        & \shortstack{Emotion\strut\\Matching $\uparrow$}
        & \shortstack{Human\strut\\Preference $\uparrow$}
        & \shortstack{Overall $\uparrow$} \\
        \midrule
        Full
        & \textbf{84.2} & \textbf{77.6} & \textbf{80.9} \\
        w/o Human-annotated
        & 83.6 & 68.0 & 75.8 \\
        w/o Label-derived
        & 77.0 & 74.8 & 75.9 \\
        w/o Caption-derived
        & 80.4 & 76.8 & 78.6 \\
        \bottomrule
    \end{tabular*}
\end{table}

\noindent\textbf{Post-training reward composition.}
As shown in Table~\ref{tab:reward_ablation}, we compares different reward configurations at 100 optimization iterations.
Without EmoPref-RM, optimizing general quality rewards ($H{+}Q$) brings a modest emotion gain via improved visual clarity, while adding generic text alignment ($TA{+}H{+}Q$) degrades emotion, motion, and HPSv3 scores, which demonstrates that generic text--video alignment reward cannot guide fine-grained facial expressions.
Conversely, optimizing EmoPref-RM alone ($E$) substantially boosts emotion alignment despite a slight visual-quality dip, whereas pairing it with either auxiliary reward ($E{+}H$ or $E{+}Q$) lifts all four metrics simultaneously.
Combining all three ($E{+}H{+}Q$) achieves the best emotion, visual, and motion scores, striking the optimal balance between emotional expressiveness and perceptual quality.

\begin{table}[t]
    \centering
    \caption{\textbf{Ablation on post-training reward composition.}
    $E$: EmoPref-RM; $H$: HPSv3; $Q$: VideoReward $\text{VQ}+\text{MQ}$; $TA$: VideoReward text alignment.}
    \label{tab:reward_ablation}
    \small
    \setlength{\tabcolsep}{4.5pt}
    \renewcommand{\arraystretch}{1.10}
    \begin{tabular*}{\columnwidth}{@{\extracolsep{\fill}}lrrrr@{}}
        \toprule
        Training rewards
        & EmoPref-RM$\uparrow$ & VQ$\uparrow$ & MQ$\uparrow$ & HPSv3$\uparrow$ \\
        \midrule
        Pre-trained & $-7.366$ & $0.949$ & $1.842$ & $9.016$ \\
        $H+Q$       & $-6.970$ & $1.221$ & $2.359$ & $9.186$ \\
        $TA+H+Q$    & $-7.125$ & $1.236$ & $2.145$ & $8.999$ \\
        \midrule
        $E$         & $-6.628$ & $0.933$ & $1.891$ & $9.133$ \\
        $E+H$       & $-6.479$ & $1.157$ & $2.121$ & $\mathbf{9.355}$ \\
        $E+Q$       & $-6.441$ & $1.241$ & $2.187$ & $9.200$ \\
        $E+H+Q$     & $\mathbf{-6.246}$ & $\mathbf{1.571}$ & $\mathbf{2.653}$ & $9.250$ \\
        \bottomrule
    \end{tabular*}
\end{table}

\section{Conclusion}
\label{sec:conclusion}
In this work, we introduce EmoPref-12K and EmoPref-Bench to facilitate preference-based supervision and evaluation of fine-grained emotion alignment in human-centric video generation.
By leveraging human-annotated, label-derived, and caption-derived preferences, EmoPref-RM achieves superior emotion matching accuracy and agreement with human judgments compared with existing video reward models.
Furthermore, incorporating EmoPref-RM into reward-guided post-training improves human-perceived emotion alignment while maintaining video quality.
These results highlight the value of emotion-specific preference supervision for both evaluating and improving emotion alignment in video generation.

\section*{LLM Usage Statement}
ChatGPT was used to assist with language editing, LaTeX formatting, figure preparation, and code debugging during manuscript preparation. 
The authors carefully reviewed all text and code and take full responsibility for all claims, citations, implementations, and reported results.

{
    \small
    \bibliographystyle{ieeenat_fullname}
    \bibliography{references}
}

\renewcommand{\encodingdefault}{T1}
\normalfont
\setlength{\textfloatsep}{20pt plus 2pt minus 4pt}
\maketitlesupplementary

\section{Dataset Construction and Human Annotation}

\noindent\textbf{Generation prompts.}
To generate candidate videos for EmoPref-12K, we construct prompts through a three-stage pipeline of template specification, LLM expansion, and rule-based verification. 
First, a structured template specifies the target emotion category, intensity, and temporal trajectory. 
Next, Gemma-3-12B expands this template with subject, scene, and observable facial and bodily cues. 
As rewriting can alter the intended dynamics, an automated check verifies that the expanded prompt preserves the target trajectory and intensity ordering without introducing extraneous emotion categories.

\noindent\textbf{Human annotation and generator composition.}
Candidate pairs are labeled through a two-round consensus protocol. By the end of Round~1, 6,889 of 14,337 candidate pairs (48.05\%) reached a valid consensus label. In Round~2, independent third annotators adjudicated the remaining pairs and resolved 5,111 additional cases, yielding the 12,000 consensus-labeled pairs in EmoPref-12K. These 12,000 pairs are sourced from five video generators: LTX-2.3 (3,342; 27.85\%), LongCat-Video (3,168; 26.40\%), MiniMax-H3 (2,907; 24.22\%), Wan2.2-T2V-A14B (2,300; 19.17\%), and HunyuanVideo-1.5 (283; 2.36\%). The smaller share of HunyuanVideo-1.5 is due to its lower proportion in the initial candidate pool rather than a lower consensus rate during annotation.

\section{Implementation Details}
\label{sec:supp-implementation}

\noindent\textbf{Data splits and tie allocation.}
Table~\ref{tab:preference_data_splits} summarizes the partition of preference pairs into the training, development, and EmoPref-Bench splits by data source. Of the 4,800 tied pairs in EmoPref-12K, 1,000 are allocated to the training split for tie supervision, while the remaining 3,800 are retained in EmoPref-12K and excluded from training.

\begin{table}[t]
    \centering
    \small
    \caption{\textbf{Preference data splits by source.} The EmoPref-12K training split comprises 6,637 strict and 1,000 tied pairs, whereas the development and EmoPref-Bench splits contain only strict preferences.}
    \label{tab:preference_data_splits}
    \renewcommand{\arraystretch}{1.06}
    \begin{tabular*}{\columnwidth}{@{\extracolsep{\fill}}lrrr@{}}
        \toprule
        Source & Train & Dev. & EmoPref-Bench \\
        \midrule
        EmoPref-12K     & 7,637 & 63  & 500 \\
        Label-derived   & 3,200 & 120 & 300 \\
        Caption-derived & 1,795 & 80  & 200 \\
        \midrule
        \textbf{Total} & \textbf{12,632} & \textbf{263} & \textbf{1,000} \\
        \bottomrule
    \end{tabular*}
\end{table}

\subsection{Reward Model Training and Inference}
EmoPref-RM is trained on the 12,632-pair training split in Table~\ref{tab:preference_data_splits}, with detailed training and inference settings summarized in Table~\ref{tab:supp-settings}. Because the Rao--Kupper BTT objective depends only on pairwise score differences, the learned scalar reward is invariant to additive shifts. Accordingly, the absolute offset and sign of raw EmoPref-RM scores carry no standalone meaning---only score differences and relative rankings are informative, and group-based advantage computation during post-training is likewise shift-invariant.

\begin{table}[t]
\centering\small
\caption{\textbf{EmoPref-RM training and inference settings.}}
\label{tab:supp-settings}
\setlength{\tabcolsep}{0pt}
\renewcommand{\arraystretch}{1.06}
\begin{tabularx}{\columnwidth}{@{}l@{\hspace{8pt}}>{\raggedright\arraybackslash}X@{}}
\toprule
Setting & Value \\
\midrule
Backbone & Qwen3-VL-4B-Instruct \\
BTT tie parameter ($\kappa$) & 5 \\
LoRA rank / $\alpha$ / dropout & 64 / 128 / 0.05 \\
LoRA target modules & Attention and MLP projections in the language model and vision encoder \\
Optimizer & AdamW \\
Learning rate & $2\times10^{-5}$ \\
Batch size & 16 pairs \\
Training epochs & 3 \\
Video sampling (train \& test) & 2\,fps \\
\bottomrule
\end{tabularx}
\end{table}

\subsection{Generator Post-Training}
We post-train Wan2.2-TI2V-5B for text-to-video generation using DiffusionNFT, optimizing only the LoRA parameters of the diffusion transformer while keeping the base weights frozen (Table~\ref{tab:supp-gen-settings}). For each rollout video, we aggregate three frozen reward signals with weights of $1.0$ for emotion alignment (EmoPref-RM), $0.25$ for frame-averaged HPSv3, and $0.25$ for the sum of VideoReward visual and motion quality. The full 300-iteration run generates 19,200 rollout videos and takes 306 GPU-hours on 8 GPUs.

\begin{table}[t]
\centering\small
\caption{\textbf{Wan2.2-TI2V-5B post-training and sampling settings.}}
\label{tab:supp-gen-settings}
\setlength{\tabcolsep}{0pt}
\renewcommand{\arraystretch}{1.06}
\begin{tabularx}{\columnwidth}{@{}>{\raggedright\arraybackslash}X@{\hspace{8pt}}l@{}}
\toprule
Setting & Value \\
\midrule
Training iterations & 300 \\
LoRA rank / $\alpha$ & 128 / 64 \\
Optimizer & Adam ($\beta_1=0.9$, $\beta_2=0.95$) \\
Learning rate & $5\times10^{-5}$ \\
DiffusionNFT coefficient ($\beta$) & 0.1 \\
Reference regularization & Velocity MSE (weight $0.04$) \\
Advantage clipping range & $[-5,\,5]$ \\
Gradient norm clipping & 1.0 \\
Timestep sampling & 4 from $[0.1,\,0.9]$ \\
\midrule
Denoising steps (train / eval) & 20 / 50 \\
CFG scale & 5.0 \\
Video resolution & $832\times704$ \\
Video length & 81 frames \\
Frame rate & 16\,fps \\
\midrule
Prompts per iteration & 8 \\
Rollouts per prompt & 8 \\
Hardware & $8\times$ NVIDIA H200 (141\,GB) \\
\bottomrule
\end{tabularx}
\end{table}

\subsection{Evaluation on EmoPref-Bench}
\begin{figure}[t]
    \centering
    \includegraphics[width=\columnwidth]{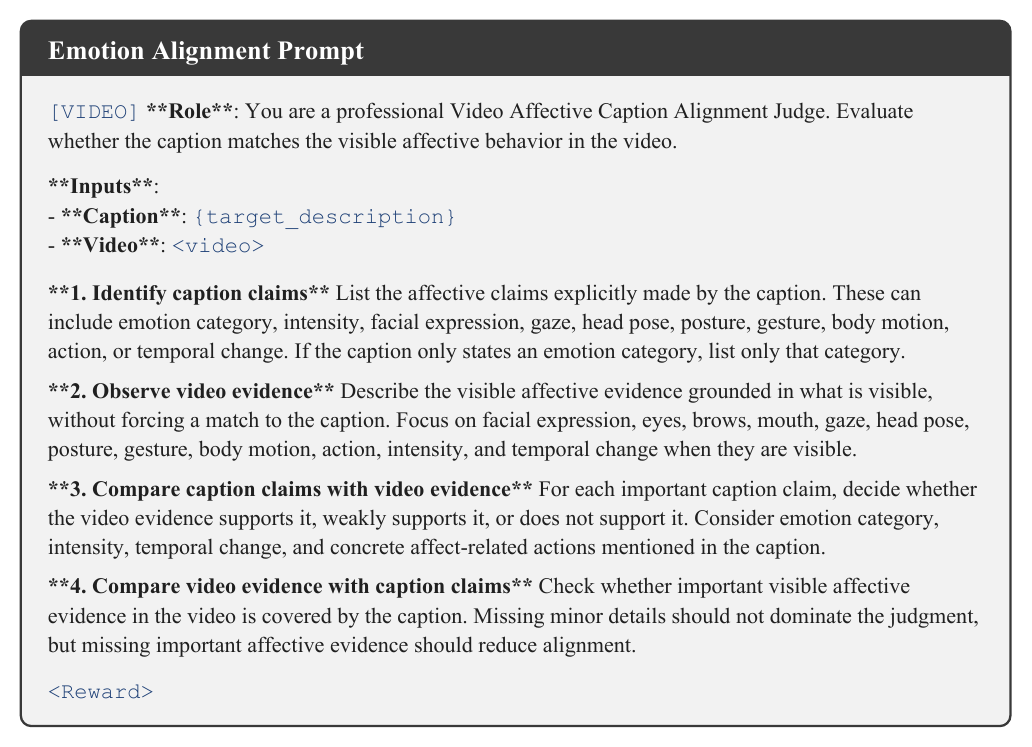}
    \caption{\textbf{Prompt template for EmoPref-RM.}}
    \label{fig:supp-rm-prompt}
\end{figure}

\begin{figure}[t]
    \centering
    \includegraphics[width=\columnwidth]{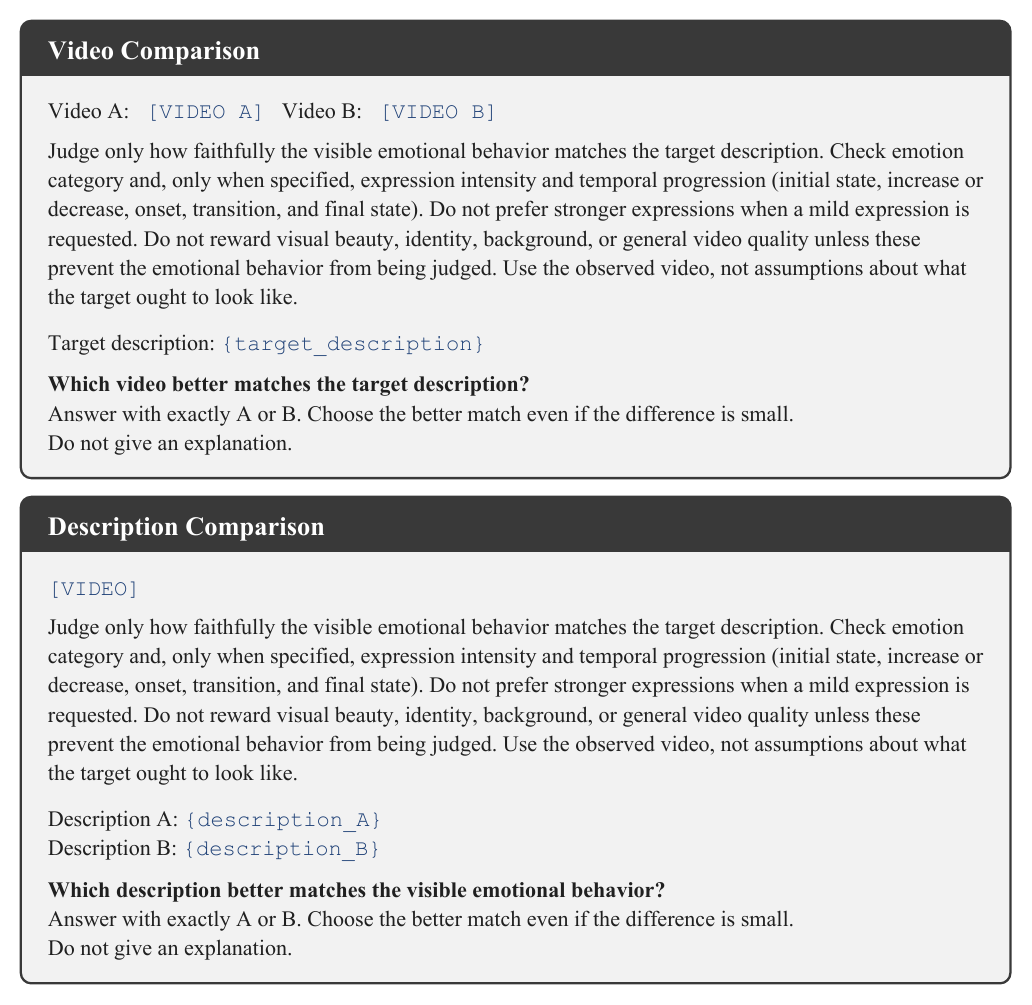}
    \caption{\textbf{Zero-shot pairwise evaluation prompt template for Qwen3-VL-4B-Instruct.}}
    \label{fig:supp-zs-prompt}
\end{figure}

Each comparison in EmoPref-Bench pairs either two candidate videos conditioned on a shared emotion description or two alternative descriptions for a fixed video. 
EmoPref-RM and the six baseline video reward models score each video--text pair independently, and a prediction is counted as correct only if the preferred pair receives a strictly higher score. 
For EmoPref-RM, we supply the structured rubric prompt in Fig.~\ref{fig:supp-rm-prompt} as a fixed input prefix and read the scalar reward directly from the hidden state of the appended \texttt{<Reward>} token. 
Following each baseline's official single-video scoring interface, we use the text--video alignment score for VideoReward, MJ-VIDEO, SoliReward, UnifiedReward, and VideoScore2, and the overall score for VisionReward-Video. 
In contrast, the zero-shot Qwen3-VL-4B-Instruct pairwise evaluator compares both candidates within a single query using the prompts in Fig.~\ref{fig:supp-zs-prompt}; we rank candidates by comparing the next-token logits for \texttt{A} and \texttt{B} (counting exact ties as incorrect) and report accuracy averaged across both candidate orderings.

\noindent\textbf{Effect of score ties.}
Across the 1,000 EmoPref-Bench pairs, EmoPref-RM produces exact score ties on only 0.2\% of pairs, whereas coarse- or discrete-scoring baselines exhibit much higher tie rates, notably VisionReward-Video (28.2\%) and VideoScore2 (8.3\%). For the zero-shot Qwen3-VL-4B-Instruct, exact logit ties between \texttt{A} and \texttt{B} occur in 38 of 2,000 judgments (1.9\%) across both candidate orderings. Awarding half credit (0.5) to exact ties---equivalent to random tie-breaking---shifts the relative ordering among some baselines, yet EmoPref-RM still leads by a wide margin (81.0\%), followed by zero-shot Qwen3-VL-4B-Instruct (68.7\%).

\section{Additional Analyses of EmoPref-RM}
\label{sec:supp-rm}

\subsection{Additional Qualitative Comparisons}
\begin{figure}[t]
\centering
\includegraphics[width=\columnwidth]{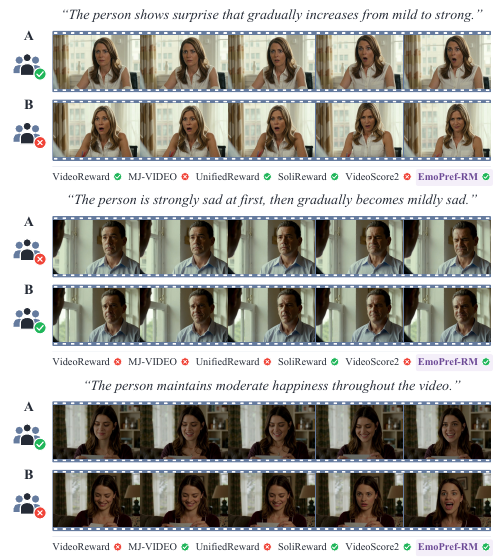}
\caption{\textbf{Additional qualitative comparisons of reward models on EmoPref-Bench.} Each example presents two candidate videos generated from the same target emotion description, with human preference annotations and model predictions marked alongside.}
\label{fig:supp-rm}
\end{figure}

Fig.~\ref{fig:supp-rm} complements Fig.~6 with the remaining three temporal trajectories: increase, decrease, and steady. Among the five shown baseline video reward models, disagreement with human annotators is most pronounced on intensity decrease, where most baselines favor the video whose frown deepens. On steady expression, the preferred video sustains a smile whereas the alternative shifts to surprise, requiring models to track expression stability over time.

\subsection{Training with Tied Preferences}
To examine how tied judgments affect ranking performance, we compare EmoPref-RM trained with the standard BT objective against the tie-aware Rao--Kupper BTT objective, and further ablate the tie parameter $\kappa$ and the number of distinct tied training pairs (Table~\ref{tab:supp-bt}). Alongside strict-preference accuracy on EmoPref-Bench, we measure threshold-free tie discrimination via tie AUROC between 100 held-out human-annotated ties and the 500 strict pairs in Human Preference Agreement, scoring each pair by its negative absolute reward margin $-|r_1 - r_2|$.

\begin{table}[t]
    \centering
    \small
    \setlength{\tabcolsep}{3pt}
    \renewcommand{\arraystretch}{1.06}
    \caption{\textbf{Ablation on training with tied preferences.}
    All scores are reported as percentages; default BTT uses $\kappa=5$ and 1,000 tied pairs. Tie AUROC evaluates discrimination between 100 held-out human-annotated ties and the 500 strict pairs in Human Preference Agreement.}
    \label{tab:supp-bt}
    \begin{tabular*}{\columnwidth}{@{\extracolsep{\fill}}lrrrr@{}}
        \toprule
        & \multicolumn{3}{c}{EmoPref-Bench} & \\
        \cmidrule(lr){2-4}
        Setting
        & \shortstack{Emotion\\Matching}
        & \shortstack{Human\\Preference}
        & Overall
        & \shortstack{Tie\\AUROC} \\
        \midrule
        BT            & 82.0 & 75.6 & 78.8 & 63.56 \\
        BTT (default) & 84.2 & 77.6 & 80.9 & \textbf{65.78} \\
        \midrule
        \multicolumn{5}{@{}l}{\emph{Tie parameter with 1,000 tied pairs}} \\
        $\kappa=2$  & 82.8 & 77.4 & 80.1 & 63.16 \\
        $\kappa=10$ & 84.2 & \textbf{78.0} & \textbf{81.1} & 63.84 \\
        \midrule
        \multicolumn{5}{@{}l}{\emph{Tied training pairs with $\kappa=5$}} \\
        2,000 & \textbf{84.8} & 76.0 & 80.4 & 63.54 \\
        3,000 & 84.2 & 74.8 & 79.5 & 63.61 \\
        \bottomrule
    \end{tabular*}
\end{table}
Compared with standard BT, default BTT ($\kappa=5$, 1,000 tied pairs) improves accuracy on both EmoPref-Bench subsets, raising Objective Emotion Matching from 82.0\% to 84.2\%, Human Preference Agreement from 75.6\% to 77.6\%, and overall accuracy from 78.8\% to 80.9\%, while increasing tie AUROC from 63.56\% to 65.78\%. Across $\kappa \in \{2, 5, 10\}$ with 1,000 tied pairs, all BTT variants consistently outperform BT (80.1\%--81.1\% overall), showing that the gain is robust to the choice of $\kappa$. While $\kappa=10$ is marginally higher on EmoPref-Bench (81.1\% vs.\ 80.9\%), the default $\kappa=5$ achieves clearly stronger tie AUROC (65.78\% vs.\ 63.84\%), providing the best overall balance between strict-preference accuracy and tie discrimination. Finally, under the same update and tied-pair exposure budget, expanding the pool from 1,000 to 2,000 or 3,000 distinct tied pairs yields no further gain and lowers both Human Preference Agreement and tie AUROC, indicating that 1,000 tied pairs already provide sufficient tie supervision.

\subsection{Frame Sampling Rate}
\begin{figure}[t]
\centering
\includegraphics[width=\columnwidth]{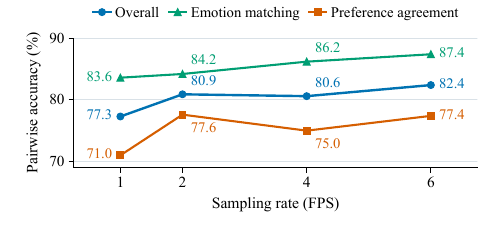}
\caption{\textbf{Effect of frame sampling rate on EmoPref-Bench.}}
\label{fig:supp-fps}
\end{figure}

To examine how temporal granularity affects reward modeling, we train and evaluate EmoPref-RM across frame sampling rates from 1 to 6\,fps. As shown in Fig.~\ref{fig:supp-fps}, overall accuracy increases from 77.3\% at 1\,fps to 80.9\% at 2\,fps, remains comparable at 4\,fps (80.6\%), and reaches 82.4\% at 6\,fps. Across the two evaluation protocols, Objective Emotion Matching improves monotonically with denser sampling, rising from 83.6\% at 1\,fps to 87.4\% at 6\,fps. In contrast, Human Preference Agreement achieves its primary gain between 1 and 2\,fps (71.0\% to 77.6\%), while higher sampling rates yield no further improvement (75.0\% at 4\,fps and 77.4\% at 6\,fps). Although increasing the sampling rate from 2 to 6\,fps triples the number of sampled frames, it yields only a modest gain in overall accuracy (+1.5\%) and no improvement in Human Preference Agreement. We therefore adopt 2\,fps as our default setting, achieving a favorable trade-off between alignment accuracy and computational cost during both reward modeling and online post-training.

\subsection{Facial and Temporal Sensitivity across Reward Models}
We extend the diagnostic analysis in Table~2 of the main paper to six baseline video reward models under the same evaluation protocol (Sec.~5.2). Each model scores an original prompt and its direction-reversed counterpart under both forward and time-reversed playback across three input conditions: original videos, frame-shuffled sequences, and face-masked sequences. Specifically, each direction-reversed prompt preserves the target emotion category and intensity while inverting the temporal trajectory---for example, reversing ``\textit{The person changes from neutral to clear moderate fear, then holds the fear expression.}'' to ``\textit{The person changes from clear moderate fear to neutral, then holds the neutral expression.}'' A model is counted as favoring a prompt only when it assigns a strictly higher score; exact score ties are not credited to either direction.

\begin{table*}[t]
\centering
\small
\caption{\textbf{Facial and temporal sensitivity across reward models (\%).} $P_{\mathrm{F}}$ and $P_{\mathrm{R}}$ denote the percentage of videos where a model assigns a strictly higher score to the original prompt under forward and time-reversed playback, respectively (exact score ties are not credited). Bidirectional measures the percentage of videos where the model favors the original prompt forward and the direction-reversed prompt backward.}
\label{tab:supp-model-controls}
\renewcommand{\arraystretch}{1.06}
\begin{tabular*}{\textwidth}{@{\extracolsep{\fill}}lrrrrrrrrr@{}}
\toprule
& \multicolumn{3}{c}{Original} & \multicolumn{3}{c}{Frame shuffling} & \multicolumn{3}{c}{Face masking} \\
\cmidrule(lr){2-4}\cmidrule(lr){5-7}\cmidrule(lr){8-10}
Reward model & $P_{\mathrm{F}}$ & $P_{\mathrm{R}}$ & Bidirectional & $P_{\mathrm{F}}$ & $P_{\mathrm{R}}$ & Bidirectional & $P_{\mathrm{F}}$ & $P_{\mathrm{R}}$ & Bidirectional \\
\midrule
VideoReward & 67.0 & 47.0 & 24.0 & 55.0 & 57.0 & 8.0 & 39.0 & 40.0 & 2.0 \\
MJ-VIDEO & 46.0 & 38.0 & 8.0 & 41.0 & 39.0 & 3.0 & 41.0 & 43.0 & 1.0 \\
SoliReward & 55.0 & 45.0 & 14.0 & 52.0 & 53.0 & 6.0 & 55.0 & 53.0 & 6.0 \\
UnifiedReward & 70.0 & 29.0 & 44.0 & 44.0 & 49.0 & 15.0 & 48.0 & 42.0 & 17.0 \\
VisionReward-Video & 31.0 & 12.0 & 7.0 & 18.0 & 18.0 & 1.0 & 0.0 & 0.0 & 0.0 \\
VideoScore2 & 36.0 & 33.0 & 16.0 & 35.0 & 33.0 & 10.0 & 32.0 & 48.0 & 5.0 \\
\midrule
\textbf{EmoPref-RM (Ours)} & 91.0 & 6.0 & 86.0 & 47.0 & 47.0 & 28.0 & 42.0 & 39.0 & 6.0 \\
\bottomrule
\end{tabular*}
\end{table*}

As shown in Table~\ref{tab:supp-model-controls}, EmoPref-RM exhibits substantially stronger temporal directionality on original videos, achieving 86.0\% bidirectional consistency compared with 44.0\% for the strongest baseline (UnifiedReward) and much lower scores for all other baselines. Notably, for discrete- or coarse-scoring baselines such as VisionReward-Video and VideoScore2, frequent exact score ties keep both $P_{\mathrm{F}}$ and $P_{\mathrm{R}}$ well below 50\% even on original videos, reflecting weak sensitivity to trajectory reversals. Disrupting temporal order via frame shuffling sharply reduces bidirectional consistency across all models and drives $P_{\mathrm{F}}$ and $P_{\mathrm{R}}$ toward parity, confirming that EmoPref-RM relies on coherent temporal progression. Similarly, occluding facial regions collapses bidirectional consistency to near zero for EmoPref-RM (6.0\%) and nearly all baselines---with VisionReward-Video producing 100\% tied scores ($P_{\mathrm{F}}=P_{\mathrm{R}}=0.0\%$)---whereas UnifiedReward retains residual consistency (17.0\%), likely from non-facial context cues. Together, these controlled comparisons demonstrate that, unlike general video reward models, EmoPref-RM grounds its judgments in both facial cues and temporal expression dynamics.

\begin{figure}[t]
\centering
\includegraphics[width=\columnwidth]{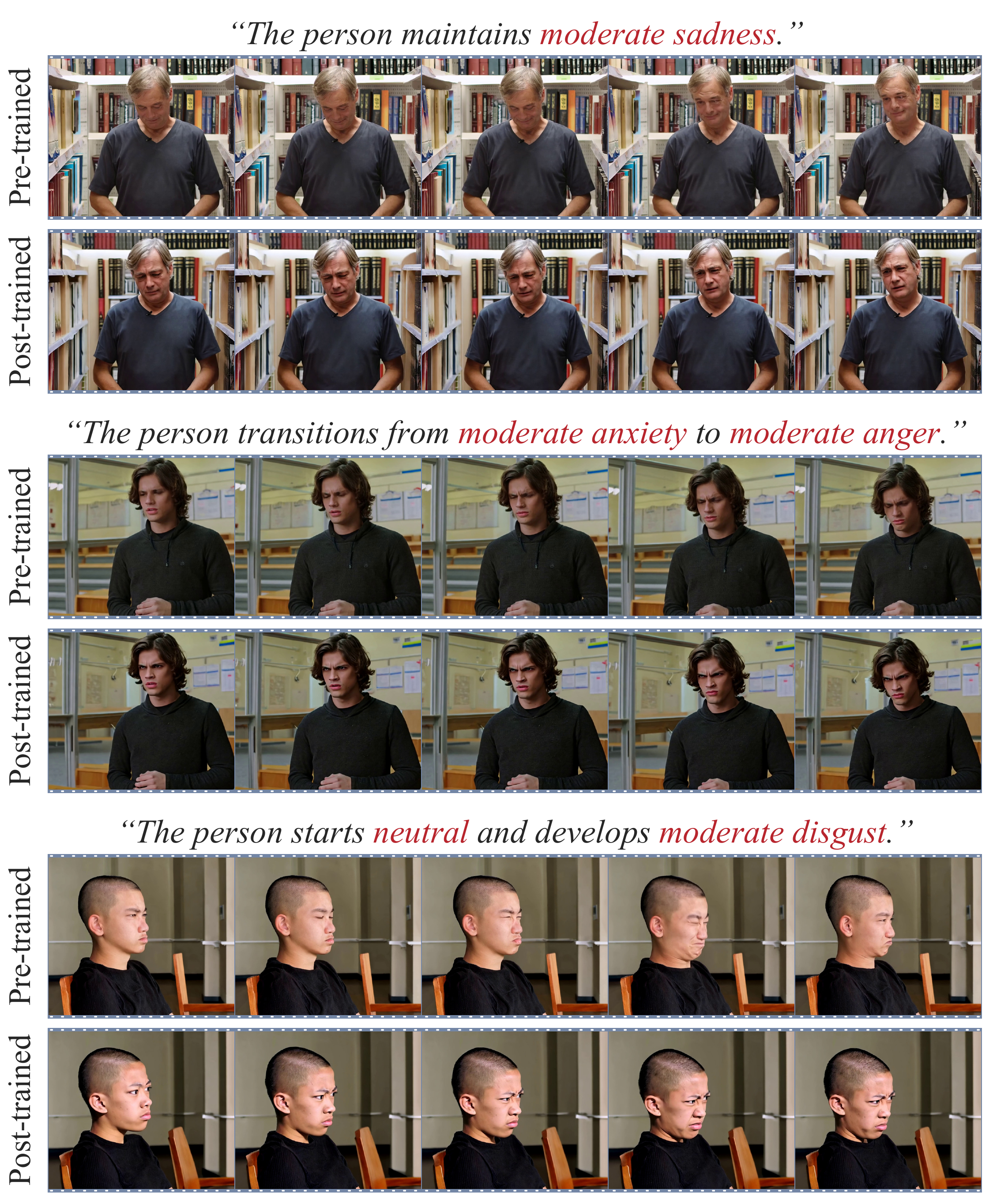}
\caption{\textbf{Additional qualitative comparisons on Wan2.2-TI2V-5B before (top) and after (bottom) post-training.} For each prompt, frames from the pre-trained and post-trained generators are temporally aligned at 1.25\,s intervals.}
\label{fig:supp-gen}
\end{figure}

\section{Additional Video Post-Training Results}
\label{sec:supp-generation}

\subsection{Qualitative Results on Wan2.2-TI2V-5B}
Fig.~\ref{fig:supp-gen} complements Fig.~8 of the main paper with the remaining three temporal trajectories: steady, transition, and onset. Across these cases, the post-trained generator follows the target expression dynamics more faithfully—sustaining steady sadness where the pre-trained model drifts into a slight smile (top), generating a clearer shift from anxiety to anger (middle), and producing a more pronounced disgust expression (bottom).

\subsection{Human Evaluation Details}
For the human evaluation of Wan2.2-TI2V-5B in Sec.~5.3, three evaluators independently rated all 160 pre- vs.\ post-trained video pairs on emotion alignment and video quality, with pair order and A/B placement randomized per evaluator. Model identities were concealed from both the evaluators during scoring and the analyst until all ratings and the analysis plan were finalized. Pooling individual votes yields 480 judgments per criterion, with post-trained win/tie/loss counts of 234/207/39 (49\%/43\%/8\%) for emotion alignment and 270/192/18 (56\%/40\%/4\%) for video quality; two-sided exact sign tests confirm statistical significance for both criteria ($p < 0.001$).

\subsection{General Video Quality Evaluation on VBench}
To verify that emotion-alignment post-training does not degrade general-purpose video generation, we evaluate Wan2.2-TI2V-5B before and after post-training on seven VBench dimensions covering 326 distinct official prompts. Following VBench's official evaluation protocol, both models generate 5 videos per prompt for six dimensions; for temporal flickering, we generate 25 candidates per prompt and score the first 5 passing VBench's static filter. As shown in Table~\ref{tab:supp-vbench}, temporal and structural stability are well preserved, with subject consistency, background consistency, motion smoothness, and temporal flickering all remaining within 0.2 points of the pre-trained baseline. Meanwhile, post-training yields clear improvements in dynamic degree ($47.78$ to $54.17$), aesthetic quality ($+1.09$), and imaging quality ($+1.06$). Overall, these results confirm that EmoPref-RM-guided post-training maintains general video stability while enhancing motion dynamism and visual quality.

\begin{table}[t]
\centering\small
\caption{\textbf{General video quality of Wan2.2-TI2V-5B on official VBench prompts.} All scores are reported on a 0--100 scale (higher is better).}
\label{tab:supp-vbench}
\setlength{\tabcolsep}{4pt}
\renewcommand{\arraystretch}{1.06}
\begin{tabular*}{\columnwidth}{@{\extracolsep{\fill}}lrr@{}}
\toprule
Dimension & Pre-trained & Post-trained \\
\midrule
Subject consistency & 94.61 & 94.64 \\
Background consistency & 96.03 & 95.84 \\
Motion smoothness & 97.92 & 97.74 \\
Temporal flickering & 99.34 & 99.23 \\
Dynamic degree & 47.78 & 54.17 \\
Aesthetic quality & 60.74 & 61.83 \\
Imaging quality & 68.73 & 69.79 \\
\bottomrule
\end{tabular*}
\end{table}

\subsection{Post-Training on Other Video Generators}
\noindent\textbf{Training setup.}
To preliminarily examine the transferability of our post-training framework across video generation backbones, we directly apply DiffusionNFT to Wan2.2-T2V-A14B and LTX-2.3 for 100 optimization iterations each. At every iteration, we sample 4 prompts and generate 8 rollout videos per prompt. For Wan2.2-T2V-A14B, we optimize LoRA parameters ($r=128$, $\alpha=64$) on both the high- and low-noise experts using Adam with an initial learning rate of $5\times10^{-5}$, rolling out 53-frame videos at $832\times480$ and 15\,fps with 16 denoising steps. For LTX-2.3, we optimize LoRA parameters ($r=\alpha=32$) on the attention and feed-forward layers of the video branch using Adam with an initial learning rate of $5\times10^{-5}$, while rolling out 121-frame videos at $768\times512$ and 24\,fps with 20 denoising steps.

\begin{table*}[t]
  \centering
  \small
  \caption{\textbf{Quantitative comparison of Wan2.2-T2V-A14B and LTX-2.3 before and after 100 post-training iterations across reward and external metrics.}}
  \label{tab:supp-transfer}
  \setlength{\tabcolsep}{4pt}
  \begin{tabular*}{\textwidth}{@{\extracolsep{\fill}}lrrrrrrrrr@{}}
    \toprule
    Model & EmoPref-RM$\uparrow$ & VQ$\uparrow$ & MQ$\uparrow$ & HPSv3$\uparrow$ & Aes.$\uparrow$ & Tech.$\uparrow$ & AQ$\uparrow$ & BC$\uparrow$ & ArcFace$\uparrow$ \\
    \midrule
    \multicolumn{10}{@{}l}{\textit{Wan2.2-T2V-A14B}} \\
    Pre-trained & $-5.102$ & $0.799$ & $1.789$ & $10.663$ & $\mathbf{99.88}$ & $16.36$ & $63.83$ & $96.51$ & $0.84$ \\
    Post-trained & $\mathbf{-4.181}$ & $\mathbf{1.179}$ & $\mathbf{2.344}$ & $\mathbf{11.032}$ & $99.84$ & $\mathbf{16.88}$ & $\mathbf{64.51}$ & $\mathbf{97.45}$ & $\mathbf{0.88}$ \\
    \midrule
    \multicolumn{10}{@{}l}{\textit{LTX-2.3}} \\
    Pre-trained & $-5.464$ & $0.784$ & $2.022$ & $9.309$ & $99.59$ & $13.40$ & $61.53$ & $\mathbf{96.01}$ & $0.76$ \\
    Post-trained & $\mathbf{-4.576}$ & $\mathbf{1.126}$ & $\mathbf{2.431}$ & $\mathbf{9.645}$ & $\mathbf{99.77}$ & $\mathbf{14.11}$ & $\mathbf{63.86}$ & $95.79$ & $\mathbf{0.84}$ \\
    \bottomrule
  \end{tabular*}
\end{table*}

\noindent\textbf{Evaluation protocol.}
Following the evaluation protocol in Sec.~5.3, we compare each post-trained generator against its pre-trained baseline on the same 160 held-out prompts. During evaluation, Wan2.2-T2V-A14B generates 81-frame videos at $832\times480$ and 16\,fps with 40 denoising steps, whereas LTX-2.3 retains its training resolution, frame count, and frame rate with 30 denoising steps. We report the training reward metrics: emotion alignment (EmoPref-RM), visual quality (VQ) and motion quality (MQ) from VideoReward, and HPSv3 averaged over frames. We also evaluate external perceptual metrics, including aesthetic (Aes.) and technical (Tech.) quality from DOVER, aesthetic quality (AQ) and background consistency (BC) from VBench, and first-frame facial identity similarity via ArcFace.

\noindent\textbf{Results.}
As shown in Table~\ref{tab:supp-transfer}, within 100 optimization iterations, both generators exhibit consistent improvements across all four training reward metrics, achieving higher emotion-alignment scores alongside gains in visual quality, motion quality, and image preference. External perceptual metrics show a similarly favorable trend: both models improve in DOVER technical quality (Tech.), VBench aesthetic quality (AQ), and facial identity consistency (ArcFace), while remaining comparable or improving on DOVER Aes.\ and VBench BC. Qualitative comparisons in Figs.~\ref{fig:wan14} and~\ref{fig:ltx23} further illustrate improved adherence to target expression dynamics on both models. Together, these initial results suggest that EmoPref-RM-guided post-training transfers promisingly beyond Wan2.2-TI2V-5B to other video generation backbones.

\subsection{External VLM-as-a-Judge Blind Evaluation}
\label{sec:supp-gpt-eval}
To independently verify emotion-alignment gains without relying on EmoPref-RM---both corroborating our human evaluation on Wan2.2-TI2V-5B and extending blind assessment to additional ablations and backbones---we evaluate four matched comparisons using GPT-6.2 Sol: main post-training on Wan2.2-TI2V-5B (Table~3 of the main paper), the reward-configuration ablation on Wan2.2-TI2V-5B (Table~5), and cross-generator post-training on Wan2.2-T2V-A14B and LTX-2.3 (Table~\ref{tab:supp-transfer}). 
Each comparison comprises 320 video pairs generated from 160 held-out prompts with two seeds per prompt. 
For every pair, the judge receives the target emotion description alongside anonymized, randomly ordered frame sequences sampled at 8\,fps and assesses overall emotion alignment.

\begin{table}[t]
\centering\small
\caption{\textbf{External blind pairwise evaluation on emotion alignment using GPT-6.2 Sol (\%).} Win/Tie/Loss rates are reported for the first-listed (EmoPref-RM-guided) model over 320 video pairs per row.}
\label{tab:supp-gpt-eval}
\setlength{\tabcolsep}{4pt}
\renewcommand{\arraystretch}{1.06}
\begin{tabular*}{\columnwidth}{@{\extracolsep{\fill}}lrrr@{}}
\toprule
Comparison & Win $\uparrow$ & Tie & Loss $\downarrow$ \\
\midrule
Wan2.2-5B: Post vs.\ Pre   & 59.7 & 2.5 & 37.8 \\
Wan2.2-5B: E+H+Q vs.\ H+Q  & 62.5 & 3.8 & 33.8 \\
Wan2.2-A14B: Post vs.\ Pre & 54.7 & 2.8 & 42.5 \\
LTX-2.3: Post vs.\ Pre     & 59.1 & 0.6 & 40.3 \\
\bottomrule
\end{tabular*}
\end{table}

As shown in Table~\ref{tab:supp-gpt-eval}, GPT-6.2 Sol consistently favors the EmoPref-RM-guided model across all four comparisons. On Wan2.2-TI2V-5B, post-training outperforms the pre-trained baseline (59.7\% vs.\ 37.8\%), aligning with our human evaluation, and achieves an even wider margin over the quality-only reward ablation without EmoPref-RM (E+H+Q vs.\ H+Q: 62.5\% vs.\ 33.8\%). This confirms that the observed gains reflect genuine emotion-alignment improvements from EmoPref-RM rather than reward hacking or general quality rewards alone. Finally, both 100-iteration transfer runs on Wan2.2-T2V-A14B and LTX-2.3 yield consistent preference gains, independently corroborating the quantitative results in Table~\ref{tab:supp-transfer}.

\section{Limitations and Future Work}
\label{sec:supp-limitations}

Our current framework focuses on short, single-subject, visual-only videos defined over discrete emotion categories, intensity levels, and predefined temporal trajectories, leaving compound emotions, multi-person interactions, and audio--visual affective congruence outside its scope. Moreover, EmoPref-RM directly outputs a single scalar score over sparsely sampled frames without explicit intermediate reasoning, leaving local temporal errors and attribute-level trade-offs implicit and requiring auxiliary quality rewards during post-training. In addition, keeping the reward model frozen during post-training may limit continual alignment as the generator improves. Future work could address these limitations by extending preference supervision to open-vocabulary compound emotions, multi-person dynamics, and unified audio--visual video generation; incorporating explicit chain-of-thought (CoT) reasoning prior to scoring for more accurate, interpretable, and temporally grounded affective feedback; and exploring iterative reward updates to continually strengthen emotion alignment across diverse video generators.

\section{Broader Impact}
\label{sec:supp-impact}
While improving emotion alignment benefits applications such as filmmaking and virtual assistants, more expressive human video synthesis carries risks of misuse, including deepfakes, non-consensual impersonation, disinformation, and other harmful or deceptive content. To mitigate these risks, all datasets, reward models, and checkpoints from this work are intended strictly for academic research and will be released under research-only terms, subject to the licenses of underlying source datasets and pre-trained models. We strongly discourage any malicious or non-consensual use and encourage pairing video generation models with watermarking and synthetic media detection tools.

\onecolumn
\enlargethispage{2\baselineskip}
\vbox{
    \captionsetup{type=figure}
    \centering
    \includegraphics[width=\linewidth, height=0.48\textheight, keepaspectratio]{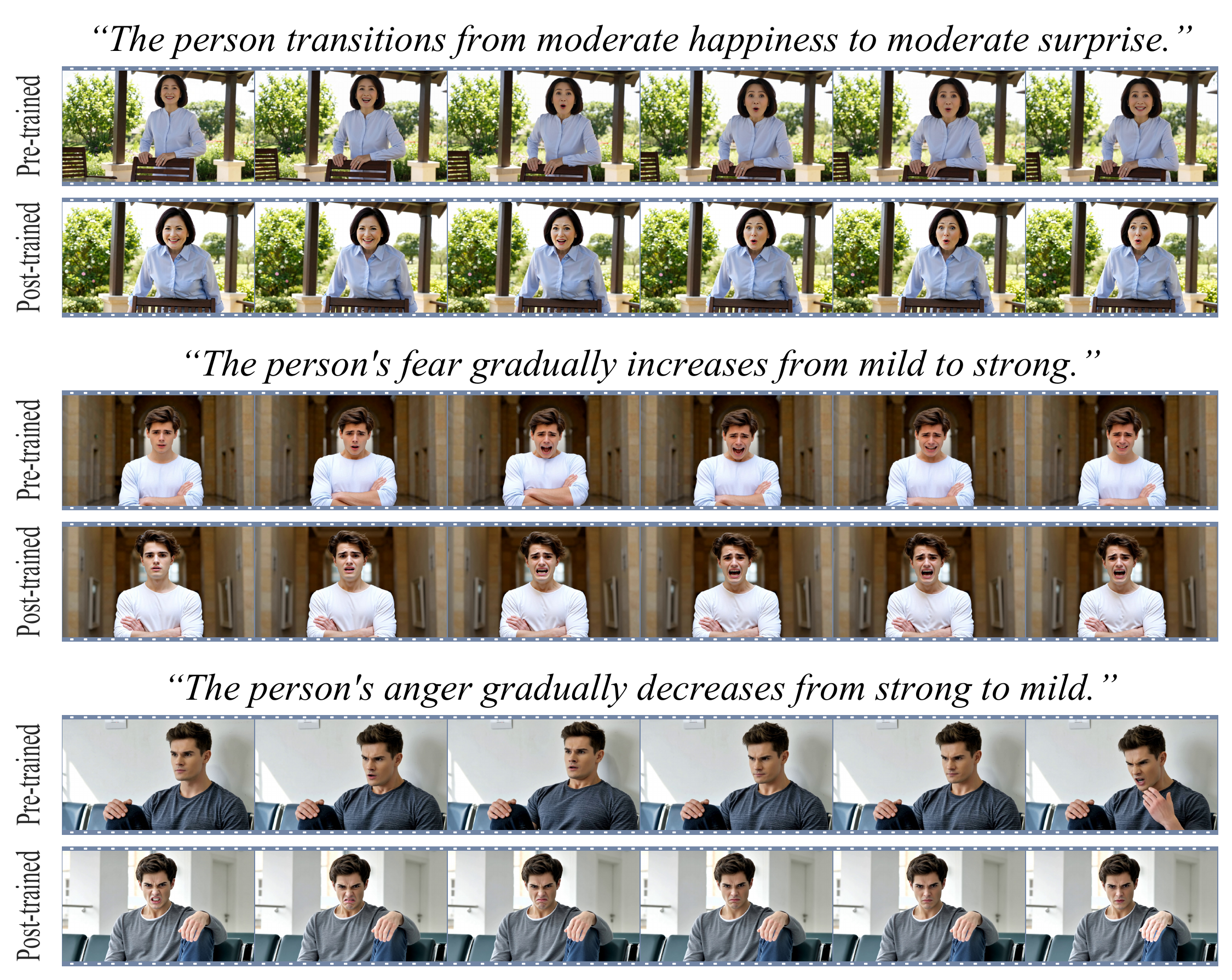}
    \caption{\textbf{Qualitative comparison on Wan2.2-T2V-A14B before (top) and after (bottom) post-training.}}
    \label{fig:wan14}

    \captionsetup{type=figure}
    \includegraphics[width=\linewidth, height=0.48\textheight, keepaspectratio]{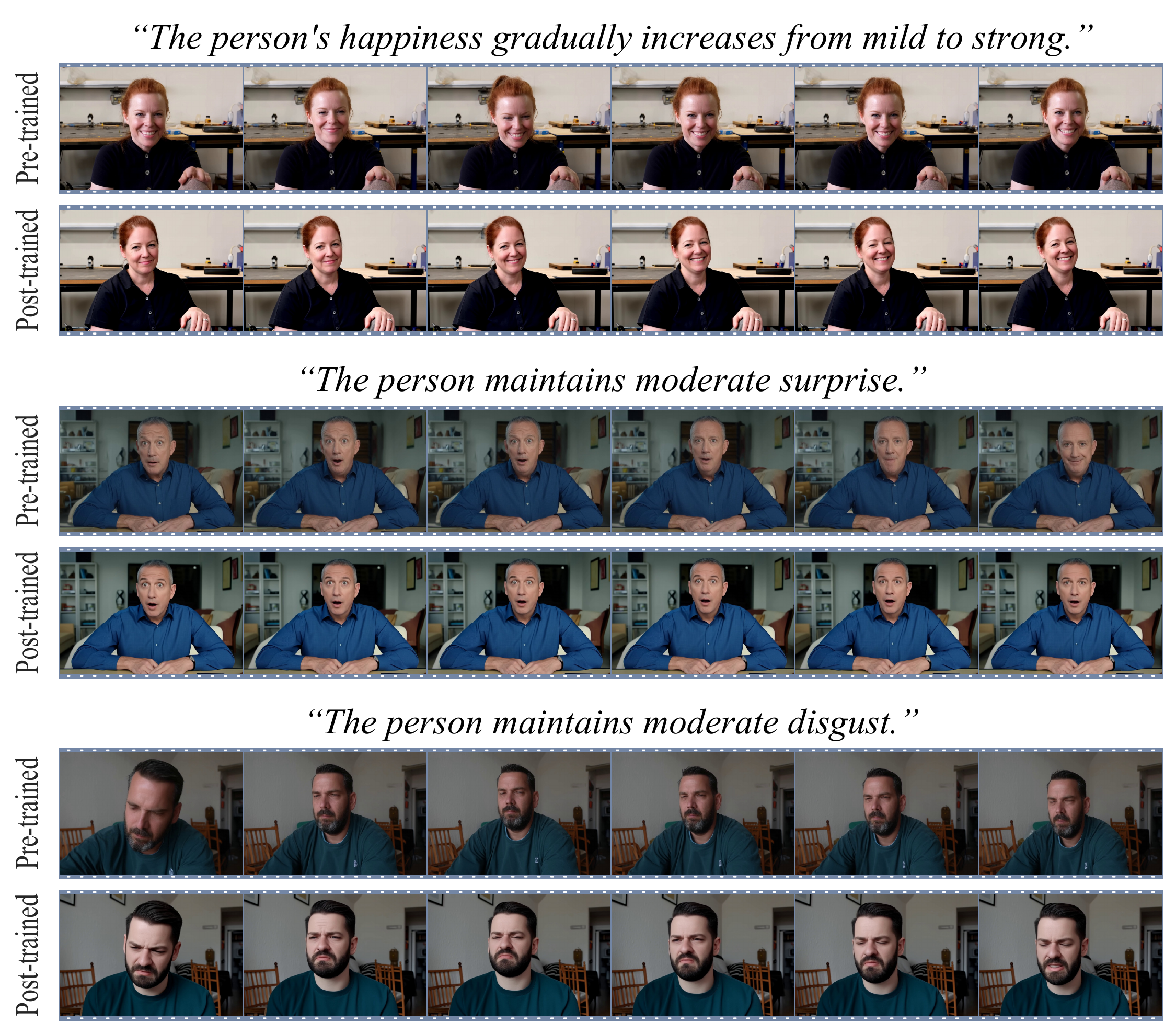}
    \caption{\textbf{Qualitative comparison on LTX-2.3 before (top) and after (bottom) post-training.}}
    \label{fig:ltx23}
}

\end{document}